\documentclass[conference]{IEEEtran}
\IEEEoverridecommandlockouts
\usepackage{tikz}
\usepackage{pgfplots}
\usepgfplotslibrary{groupplots}
\pgfplotsset{compat=1.18}
\usetikzlibrary{arrows.meta,positioning,calc,angles,quotes}
\tikzset{
  block/.style={draw,rounded corners=1.5pt,minimum height=7mm,minimum width=10mm,align=center,font=\small},
  sum/.style={draw,circle,inner sep=0pt,minimum size=4mm},
  sig/.style={-{Stealth[length=1.8mm]}},
}
\usepackage{cite}
\usepackage{amsmath,amssymb,amsfonts}
\usepackage{algorithmic}
\usepackage{graphicx}
\usepackage{textcomp}
\usepackage{xcolor}
\usepackage{booktabs}
\def\BibTeX{{\rm B\kern-.05em{\sc i\kern-.025em b}\kern-.08em
    T\kern-.1667em\lower.7ex\hbox{E}\kern-.125emX}}
\begin{document}

\title{Feedback Controller Design for Camera-Guided Precision Insertion Task for an Industrial Robot Arm for Robust Performance
\thanks{*All authors contributed equally to this work}
}

\author{\IEEEauthorblockN{Ashik E Rasul, and Diego Jose Batista}
\IEEEauthorblockA{School of Mechanical Engineering, Purdue University, West Lafayette, IN, USA}}

\date{}
\maketitle

\begin{abstract}
Precision insertion is a common task performed by Industrial manufacturing robots. Traditionally, such tasks are performed based on a periodic calibration that defines the mold pose, where the insertion is to be done, relative to the robot end-effector pose. During the insertion cycle, the mold position and the tool pose relative to the robot wrist are assumed to be fixed. However, both of them may deviate from the calibrated position during the cycle, resulting in incorrect insertion and subsequent machine downtime for frequent recalibration. This paper presents a camera-feedback correction loop to address such calibration drift. We model the insertion tool as a rigid body hinged at a pivot and decouple the angular and linear offset errors into two single-input single-output loops. The plant of each loop comprises six joint servos blended through the manipulator Jacobian and a delayed camera measurement. As the actual plant transfer function is not known, we use frequency response to obtain a Bode plot of the plant and apply loop-shaping methodologies to the measured plant to design a lag-lag controller for nominal performance. Additionally, the plant may exhibit uncertainty due to different mold poses. Therefore, we apply a robust-performance methodology to verify the controller that guarantees stability and performance under such uncertainties.

Finally, we validate our controller on a UR5e robot through simulation to show that the designed controller can perform the insertion task without contacting the mold wall under bounded offset conditions, under step and sinusoidal disturbance and plant uncertainties. 
\end{abstract}

\section{Introduction}

\begin{figure}[t]
    \centering
    \includegraphics[width=0.87\linewidth]{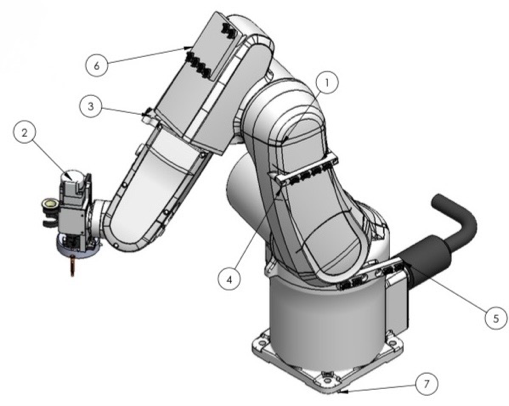}
     \caption{Industrial robotic arm with an insertion tip}
    \label{viper}
\end{figure}

This project was motivated by a real-world challenge encountered in a medical-device manufacturing plant in Puerto Rico, where one of the authors works as a full-time engineer. A six-degree-of-freedom (6-DOF) (Omron Viper) robotic arm, as shown in Figure~\ref{viper}, is tasked with dispensing medical adhesive into a silicone-overmolded seal using a plastic syringe tip through a circular injection port. The existing system utilizes machine vision to identify the port center and applies a predetermined calibration offset to position the dispensing tip. The calibration offset is updated every two hours. However, repeated mechanical contact with the injection port can progressively deform the plastic dispensing tip, resulting in positional deviation. Additionally, the mold may shift in position from the identified mold center within the cycle. Such deviations increase the likelihood of insertion failures and further tip deformation. Although more frequent calibration could reduce positioning errors, each calibration requires approximately 15 minutes of downtime, negatively affecting manufacturing throughput. 

\begin{figure}
    \centering
    \includegraphics[width=0.65\linewidth]{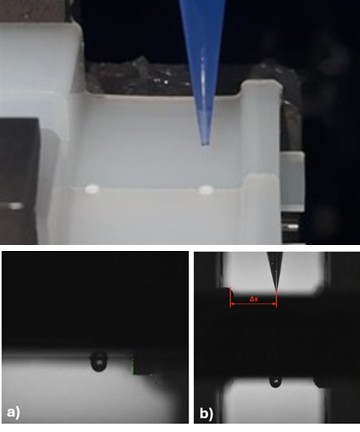}
    \caption{(Top) Adhesive application setup with a plastic syringe. (Bottom) (a) Current camera setup shows only the mold position. (b) proposed setup to expand camera FOV that can measure the Syringe tip position.}
    \label{tip}
\end{figure}

This paper proposes a vision-based feedback controller that compensates for lateral tip deviation before insertion. By expanding the field of view of the existing side-view inspection camera as shown in Figure~\ref{tip}, the system can measure the dispensing tip position relative to a fixed reference on the injection-port fixture. The controller calculates the lateral positioning error and applies the required correction to tool position before insertion. Given the project's time constraints, the initial design limits compensation to the XZ plane, models the insertion port as a simple slot, and recreates the scenario in simulation using a single camera and the readily available UR5e robot model from the MATLAB Robotics Toolbox.

As the exact plant model is unknown, in this work we follow the following design approach. First, we use a frequency response to excite the system to measure the plant magnitude and phase. Second, we set up the nominal performance specifications such as reference tracking, Phase Margin, Gain Margin, and stability margin, and apply the loop-shaping methodology to design a controller that achieves the desired specifications. Third, we verify the controller for robustness to handle plant uncertainty arising from different mold positions. Finally, we validate the designed controller on a UR5e robot in simulation, performing a similar precision insertion task under different disturbance scenarios, and show that it provides the desired robust performance.

\section{Literature Review}
\label{sec:literature_review}

\subsection{Camera-Guided Precision Insertion and Alignment}
Precision insertion, assembly, and dispensing tasks in industrial manufacturing frequently suffer from positional uncertainty caused by kinematic tolerances, fixture or mold drift, tool or syringe tip deflection, and periodic calibration downtime~\cite{pintelon2012}. While force/torque control and passive or active compliance are widely used once physical contact occurs, visual servoing enables non-contact alignment prior to and during insertion so that tip position and orientation errors are corrected before wall contact or jamming takes place~\cite{pomares2019visual, shen2023learning, rosales2024visual}. In tight-clearance insertion workflows, closed-loop visual feedback allows a manipulator to regulate relative pose errors against visual features or reference landmarks despite target or tool offsets~\cite{shen2023learning, rosales2024visual}.

\subsection{Frequency-Domain Identification and Robust Loop Shaping}
A central challenge in vision-in-the-loop control is that feedback delay erodes phase margin and restricts the crossover frequency; prior work addresses this through discrete-time formulation, feature prediction, observer-based compensation, and frequency-domain modeling of the combined actuator, plant, and feedback path~\cite{liu2024discrete, peng2022constrained, gudin2008robust}.

When exact analytical plant models are unavailable or vary across operating configurations, frequency-domain identification combined with classical and $H_\infty$ loop shaping provides a direct path from measured frequency responses to guaranteed stability and performance margins~\cite{pintelon2012, galdos2007robust}.

\subsection{PLC--Vision Integration and Communication Latency}
In industrial automation cells, closing a control loop between a machine-vision sensor and a programmable logic controller (PLC) introduces latencies from camera exposure, frame transfer, image processing, fieldbus communication, and PLC scan execution, which add dead time that constrains closed-loop bandwidth and responsiveness~\cite{vieira2024performance, maslanka2025integration, liang2026plc}.

In our system, image capture, processing, and transmission delay the visual measurement, and a measurement is valid only while the tool pivot and tip remain within the camera field of view and the tip remains above the mold, alongside PLC pre-insertion correction logic. Explicitly modeling this aggregate feedback delay, together with the camera sample-and-hold and the joint servo lags, captures the practical timing constraints of camera-guided PLC actuation~\cite{vieira2024performance, maslanka2025integration}.

\subsection{Simulation and Hardware Validation Methodology}
In robotics control literature, closed-loop simulation is widely used to evaluate tracking accuracy, disturbance rejection, and constraint satisfaction under sensor delays, noise, and parameter variations before or alongside physical testing~\cite{shen2023learning, liu2024discrete, peng2022constrained}.

\section{Problem Statement}
We assume the rigid tip of the insertion tool of length $L_t$ hangs from a pivot $Q$ on the robot flange. The initial inverse kinematics of the robot moves the flange parallel to the slot axis with a linear offset $x_p$ and angular offset $\theta_e$. The tip point error can be obtained as:
\begin{equation}
x_e = x_p + L_t\sin\theta_e
\label{eq_error}
\end{equation}

Let the tool diameter $D_t$, slot width $w_s$, clearance during insertion is $c=\frac{1}{2}(w_s-D_t)$. In order to avoid any contact with the mold wall at the insertion height $h_i$ the following condition must hold: 

\begin{align}
    \max(|x_e|,|x_e-h_i \tan\theta_e|) \leq c
    \label{eq_no_cont}
\end{align}
We know, 
\begin{align*}
    |x_e|+|h_i\tan\theta_e|&\geq |x_e-h_i \tan\theta_e| \quad \text{and}\\ |x_e|+|h_i\tan\theta_e|&\geq |x_e|
\end{align*} we can write a sufficient no contact condition under small angle condition as:  
\begin{align}
    &|x_e|+|h_i\tan\theta_e|\leq c \nonumber\\
     \approx &|x_e|+|h_i\theta_e|\leq c
\end{align}

\begin{figure}
    \centering
    \includegraphics[width=0.85\linewidth]{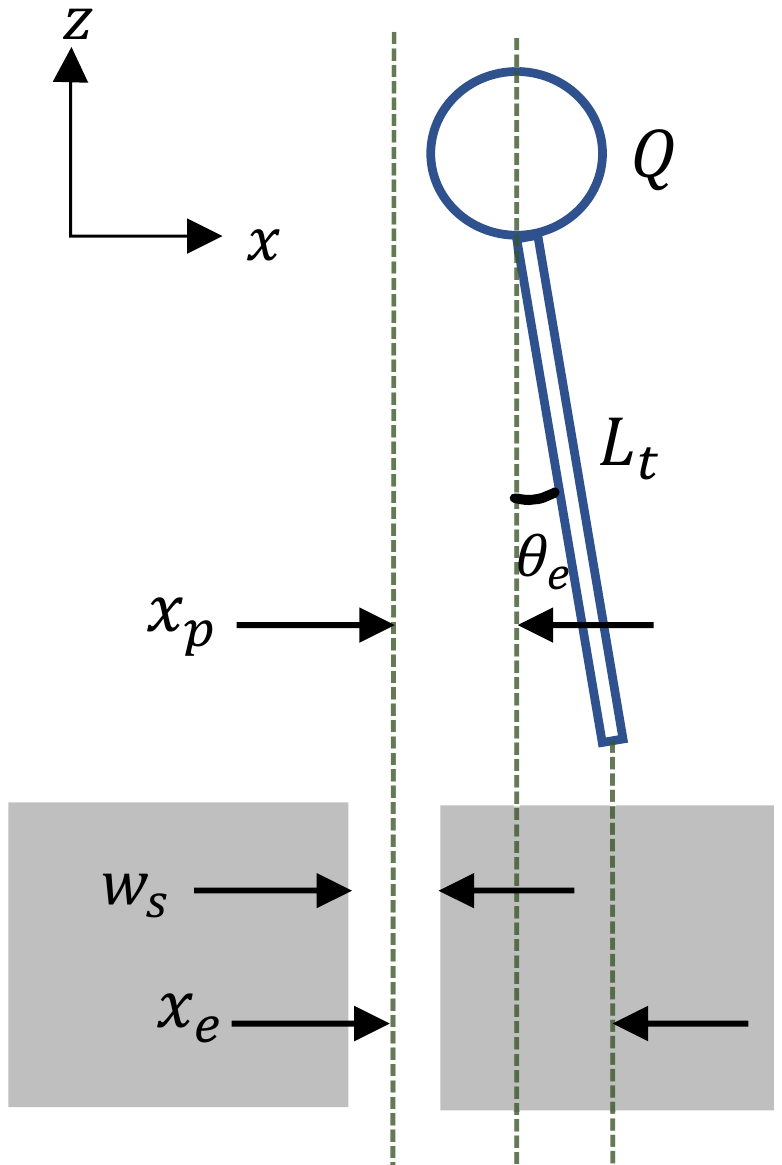}
    \caption{Geometry in the camera plane: tip hinged at the pivot $Q$, tilted by $\theta_e$; pivot offset $x_p$ and tip-point offset $x_e$ from the slot axis.}
    \label{fig:geometry}
\end{figure}

\section{System Modeling}
\subsection{Correction Kinematics and Decoupling}
In the XZ plane, two correction actions are required to achieve the no-contact objective: a rotation $u_\theta$ about $Q$ and a translation $u_x$ of $Q$. A rotation about $Q$ does not move $Q$, and a translation does not rotate the tip. With desired outputs $y_\theta = -\theta_e$ and $y_x =-x_p$,
\begin{equation}
y_\theta = G_\theta(s)\,u_\theta + d_\theta, \qquad y_x = G_x(s)\,u_x + d_x ,
\label{eq:channels}
\end{equation}
where $G_\theta$ and $G_x$ are the robot's Cartesian servo responses. The correction map is diagonal, so the problem splits into two independent single-input single-output (SISO) loops. From (\ref{eq_error}), driving both outputs to zero also drives $x_e$ to zero.

\subsection{Joint Servo Dynamics}
\begin{figure}

    \centering
    \includegraphics[width=\linewidth]{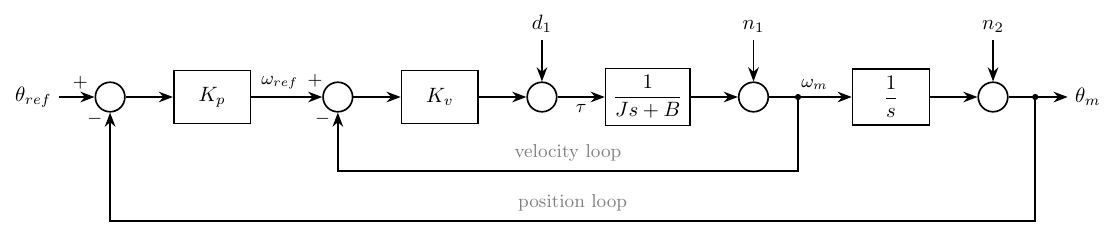}
    \caption{Robot servo control system without camera feedback}
    \label{fig:servo_feedback}
\end{figure}

Each joint, with reflected inertia $J$ and viscous friction $B$, and rotation $\theta$ follows the following equation of motion: 

\begin{align*}
    &J\ddot {\theta}+B\dot\theta =\tau, \quad \\
    &\Rightarrow Js\dot \theta(s)+B\dot \theta(s) =\tau(s) \quad \text{(Taking Laplace transformation)}\\
    & \Rightarrow \frac{\dot \theta(s)}{\tau(s)}=\frac{1}{Js+B}
    \end{align*}

As shown in figure~\ref{fig:servo_feedback}, the manufacturer's drive runs a position loop, $\omega_{ref} = K_p(\theta_{ref} - \theta_m)$ outside, and has a velocity loop, $\tau = K_v(\omega_{ref} - \dot\theta)$ inside; we assume the current loop is fast enough to be ideal. Substitution gives: 
\begin{align}
\tau =K_vK_p(\theta_{ref}-\theta)-K_v\dot\theta \\
\Rightarrow J\ddot\theta + (B + K_v)\dot\theta + K_vK_p\,\theta = K_vK_p\,\theta_{ref},
\end{align}
\begin{align}
\Rightarrow \frac{\theta}{\theta_{ref}}=G_j(s) &= \frac{\omega_j^2}{s^2 + 2\zeta_j\omega_j s + \omega_j^2}, \label{eq:Gj}\\
\omega_j^2 &= \frac{K_pK_v}{J}, \qquad 2\zeta_j\omega_j = \frac{B + K_v}{J}.
\end{align}

\subsection{Cartesian Channels}
We assume the robot inverse kinematics based on fixed camera calibration moves the end effector to an equilibrium $\mathbf q_0$. Around $\mathbf q_0$, we define forward kinematics Jacobian as: $\mathbf J_a=\partial\mathbf f/\partial\mathbf q\,|_{\mathbf q=\mathbf q_0}\in\mathbb R^{6\times 6}$. The $k$th row of $\mathbf{J_a}$ gives the sensitivity of task coordinate $k$ to each joint. A Cartesian command $\delta\mathbf p_{cmd}$ is mapped to joint commands by the inverse Jacobian $\mathbf J_a^{-1}$, executed by the joint servos and mapped back by $\mathbf J_a$
:
\begin{equation}
\delta\mathbf p = \mathbf J_a\,\mathrm{diag}\big(G_1,\dots,G_6\big)\,\mathbf J_a^{-1}\,\delta\mathbf p_{cmd}.
\end{equation}
The diagonal entry for direction $k$ is a weighted average of the joint servos,
\begin{align}
G_{kk}(s) &= \sum_{j=1}^{6} w_{kj}\,G_j(s), \\
w_{kj} &= (\mathbf J_a)_{kj}(\mathbf J_a^{-1})_{jk}, \qquad \sum_{j=1}^{6} w_{kj} = 1,
\end{align}
because the weights are the diagonal of $\mathbf J_a\mathbf J_a^{-1} = \mathbf I$. Off-diagonal weights sum to zero, so cross-coupling vanishes at steady state and appears only as a transient when fast wrist joints and slow base joints are out of step; it is treated as a disturbance.

\subsection{Camera Model}
A camera locates $Q$, the tool end $T$, and the slot axis in each frame. 
Image capture, processing, and transmission delay the measurement by $T_d$. So, the camera follows a transfer function:\begin{equation}
H(s) = e^{-sT_d}.
\label{eq:camera}
\end{equation}
A frame yields a measurement only if $Q$ and $T$ are in the field of view and $T$ is above the mold top.

\begin{figure}
    \centering
    \includegraphics[width=.95\linewidth]{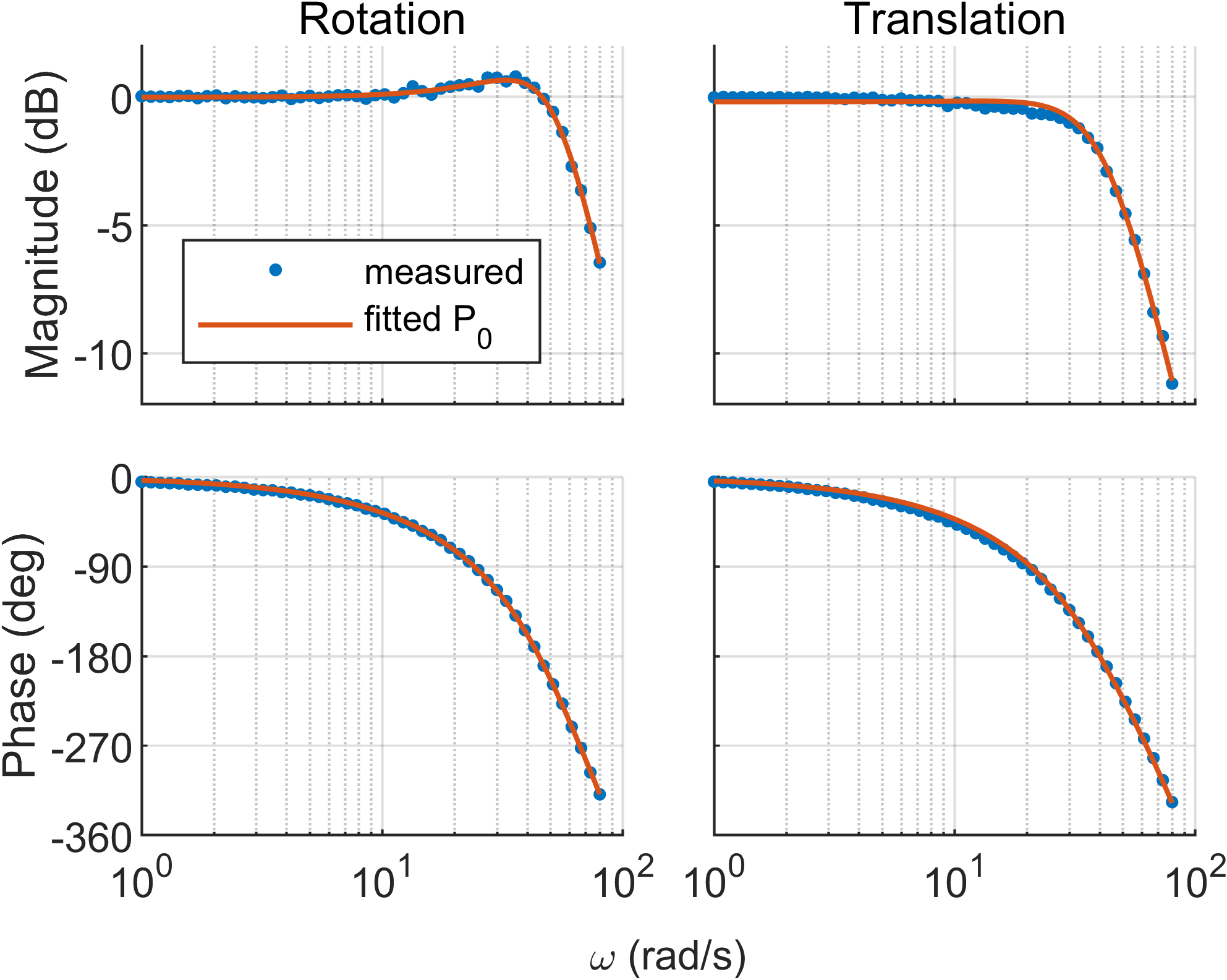}
    \caption{Measured plant from frequency response}
    \label{plant_mes}
\end{figure}

\subsection{Measured Frequency Response}
\label{sec:freq}
Since the exact transfer function is unknown, each channel's frequency response was measured with feedback open by a stepped-sine experiment: a correction $u = A\sin\omega t$ ($A = 0.5$~mm or $0.5^\circ$) at $N = 50$ frequencies $\omega_k$ from 1 to 80~rad/s, at the nominal robot pose. The phasors of $u$ and $y_m$ were obtained by least-squares fits of $a\sin\omega t + b\cos\omega t + c_0 + c_1 t$, and $\hat P_i(j\omega_k) = Y/U$~\cite{pintelon2012}.

\subsubsection{Model Structure}
Following the servo dynamics (\ref{eq:Gj}) and the camera delay (\ref{eq:camera}), each channel $i \in \{\theta, x\}$ is modeled as a dominant second-order system with a pure delay,
\begin{equation}
P_i(j\omega) = \frac{K_i\,\omega_{n,i}^2}{\omega_{n,i}^2 - \omega^2 + j\,2\zeta_i\omega_{n,i}\omega}\, e^{-j\omega \tau_{d,i}},
\label{eq:P_model}
\end{equation}
where $K_i$ is the static gain, $\omega_{n,i}$ the natural frequency, $\zeta_i$ the damping ratio, and $\tau_{d,i}$ the effective delay. Because $|e^{-j\omega \tau_{d,i}}| = 1$, the delay does not affect the magnitude; hence $K_i$, $\omega_{n,i}$, and $\zeta_i$ are identified from the magnitude alone, and $\tau_{d,i}$ from the remaining phase. Both steps are linear least-squares problems.

\subsubsection{Magnitude Fit}
Inverting the squared magnitude of (\ref{eq:P_model}) gives
\begin{equation}
\frac{1}{|P_i(j\omega)|^2} = \frac{(\omega_{n,i}^2 - \omega^2)^2 + 4\zeta_i^2\omega_{n,i}^2\omega^2}{K_i^2\,\omega_{n,i}^4} = \beta_0 + \beta_1\,\omega^2 + \beta_2\,\omega^4,
\label{eq:invmag}
\end{equation}
with
\begin{equation}
\beta_0 = \frac{1}{K_i^2}, \qquad \beta_1 = \frac{4\zeta_i^2 - 2}{K_i^2\,\omega_{n,i}^2}, \qquad \beta_2 = \frac{1}{K_i^2\,\omega_{n,i}^4}.
\end{equation}
Equation (\ref{eq:invmag}) is linear in $(\beta_0, \beta_1, \beta_2)$. With measured magnitudes $m_k = |\hat P_i(j\omega_k)|$, the coefficients are the least-squares solution of
\begin{equation}
\begin{bmatrix} 1 & \omega_1^2 & \omega_1^4 \\ \vdots & \vdots & \vdots \\ 1 & \omega_N^2 & \omega_N^4 \end{bmatrix}
\begin{bmatrix} \beta_0 \\ \beta_1 \\ \beta_2 \end{bmatrix}
=
\begin{bmatrix} m_1^{-2} \\ \vdots \\ m_N^{-2} \end{bmatrix},
\end{equation}
from which
\begin{equation}
K_i = \beta_0^{-1/2}, \qquad \omega_{n,i} = \left(\frac{\beta_0}{\beta_2}\right)^{1/4}, \qquad \zeta_i = \frac{1}{2}\sqrt{2 + \frac{\beta_1}{\sqrt{\beta_0\beta_2}}}.
\end{equation}

\subsubsection{Phase Fit}
With the unwrapped measured phase $\phi_k$ (rad), the second-order phase
\begin{equation}
\phi_{G,k} = -\operatorname{atan2}\!\left(2\zeta_i\omega_{n,i}\omega_k,\; \omega_{n,i}^2 - \omega_k^2\right)
\end{equation}
is subtracted to form the residual $r_k = \phi_k - \phi_{G,k} \approx -\omega_k \tau_{d,i}$. Minimizing $\sum_{k}(r_k + \omega_k \tau_{d,i})^2$ gives
\begin{equation}
\tau_{d,i} = -\frac{\sum_{k=1}^{N}\omega_k\, r_k}{\sum_{k=1}^{N}\omega_k^2}.
\end{equation}
A residual that is linear in $\omega_k$ and passes through the origin confirms the assumed structure; curvature would indicate unmodeled dynamics.

\subsubsection{Identified Nominal Plants}
Fig.~\ref{plant_mes} shows the measured response. The magnitude is unity up to about 15~rad/s, while the phase falls steeply with frequency, the signature of a dominant delay ($\tau_{d,\theta} = 41.8$~ms, $\tau_{d,x} = 42.2$~ms). The rotation channel is faster and less damped ($\omega_{n,\theta} = 53.0$~rad/s, $\zeta_\theta = 0.558$) than the translation channel ($\omega_{n,x} = 43.1$~rad/s, $\zeta_x = 0.678$). The nominal plants are fitted as:
\begin{align}
P_\theta(s) &= \frac{2809\,e^{-0.0418s}}{s^2 + 59.19\,s + 2811}, \label{eq:Ptheta}\\
P_x(s) &= \frac{1821\,e^{-0.0422s}}{s^2 + 58.48\,s + 1860}. \label{eq:Px}
\end{align}

\section{Controller Design}
\subsection{Design Specifications}
We assume the parameters described in Table~\ref{spec} to derive the design specifications for the controller.
\begin{table}[t]
\centering
\caption{Tip, slot, and disturbance parameters.}
\label{tab:params}
\footnotesize
\setlength{\tabcolsep}{3pt}
\renewcommand{\arraystretch}{1.15}
\begin{tabular}{@{}llcc@{}}
\hline
Quantity & Expression & Value\\
\hline
\multicolumn{4}{@{}l}{\textit{Geometry}}\\
Slot width & $w_s$ & {3.0 mm}\\
Tip diameter & $D_t$ & {1.6 mm}\\
Clearance & $c=(w_s-D_t)/2$ & {0.7 mm}\\
Tool length & $L_t$ & \multicolumn{2}{c}{$40$ mm}\\
Insertion Depth & $h_i$ & \multicolumn{2}{c}{$10$ mm}\\
Maximum linear Offset &$d_x$ & {1 mm}\\
Maximum angular offset&$d_\theta$ & {$2.3^\circ$} \\
\hline
\end{tabular}
\label{spec}
\end{table}
Allocating $c$ between the channels  $i \in \{\theta, x\}$ gives the tolerances $\epsilon_i$ and the required attenuations $W_i = d_i/\epsilon_i$. This allocation is a design choice that can be adjusted by trial and error based on the controller behavior against the following specifications.

\begin{align*}
\epsilon_x =& 0.25~\text{mm}, \\ \epsilon_\theta =& \frac{c - \epsilon_x}{L_t + h_i} = 0.009~\text{rad or } 0.52^\circ, \\ W_x =&\frac{d_x}{\epsilon_x}= 4.00, \\\quad W_\theta =&\frac{d_\theta}{\epsilon_\theta} =4.46 .
\end{align*}
\noindent
\noindent
\begin{enumerate}

\item[S1)] We choose \textit{$1\%$ Steady-state error to a step offset.} By the final value theorem:
\begin{equation}
|e_{ss}|=\lim_{s\to0}s\,\frac{1}{1+P_i(s)C(s)}\,\frac{d_i}{s}=\frac{d_i}{1+P_i(0)\,C(0)}\le\frac{d_i}{100},
\end{equation}
which requires $C(0)\ge99/P_i\approx40~dB$.

    \item [S2)]
For $d_i(t) = A_i\sin\omega t$ with $\omega \le \omega_r = 0.5$~rad/s, the steady-state error amplitude is $|S(j\omega)|A_i \le \epsilon_i$, where $S = 1/(1+L_o)$ and $L_o = P_iC$:
\begin{equation}
|1 + L_o(j\omega)| \ge W_i \;\Leftarrow\; |L_o(j\omega)| \ge W_i + 1, \quad \omega \le \omega_r ,
\end{equation}
\begin{align}
x:&\; |L_o| \ge 4.00 + 1 = 5.00~(14.0~\text{dB}), \\ \qquad \theta:&\; |L_o| \ge 4.46 + 1 = 5.46~(14.7~\text{dB}).
\end{align}

\item [S3)] The error overshoots toward the opposite wall by $M_p d_i$, which must stay within $\epsilon_i$:
\begin{equation}
M_p = e^{-\pi\zeta_{cl}/\sqrt{1 - \zeta_{cl}^2}} \le \frac{1}{W_\theta} \;\Rightarrow\; \zeta_{cl} \ge 0.43 \;\Rightarrow\; \text{PM} \ge 43^\circ .
\end{equation}

\item [S4)] Stability margin, $M_s = \|S\|_\infty \le 1.4\Rightarrow SM = 1/M_s = 0.714$, which implies
\begin{align}
\mathrm{GM} &\ge \frac{M_s}{M_s - 1} = 10.9~\text{dB}, \qquad\\ \mathrm{PM} &\ge 2\sin^{-1}\left(\frac{1}{2}SM\right) = 41.8^\circ .
\end{align}
We choose PM $\ge 60^\circ$ to leave margin for plant uncertainty.

\item[S5)] \textit{Noise attenuation.} The measurement noise $n$ is to be attenuated for $\omega\ge\omega_s=100$~rad/s,
we require $|T(j\omega)|\le0.01$ ($-40$~dB). For $|L_o|\ll1$, $|T(j\omega)|\approx|L_o(j\omega)|$,
so S5 becomes $|L_o(j\omega)|\le0.01$, $\omega\ge\omega_s$.

\end{enumerate}
\subsection{Nominal Loop-Shaping Design}
\label{sec:ls}

\begin{figure}[tbh]
\centering
\includegraphics[width=0.85\columnwidth]{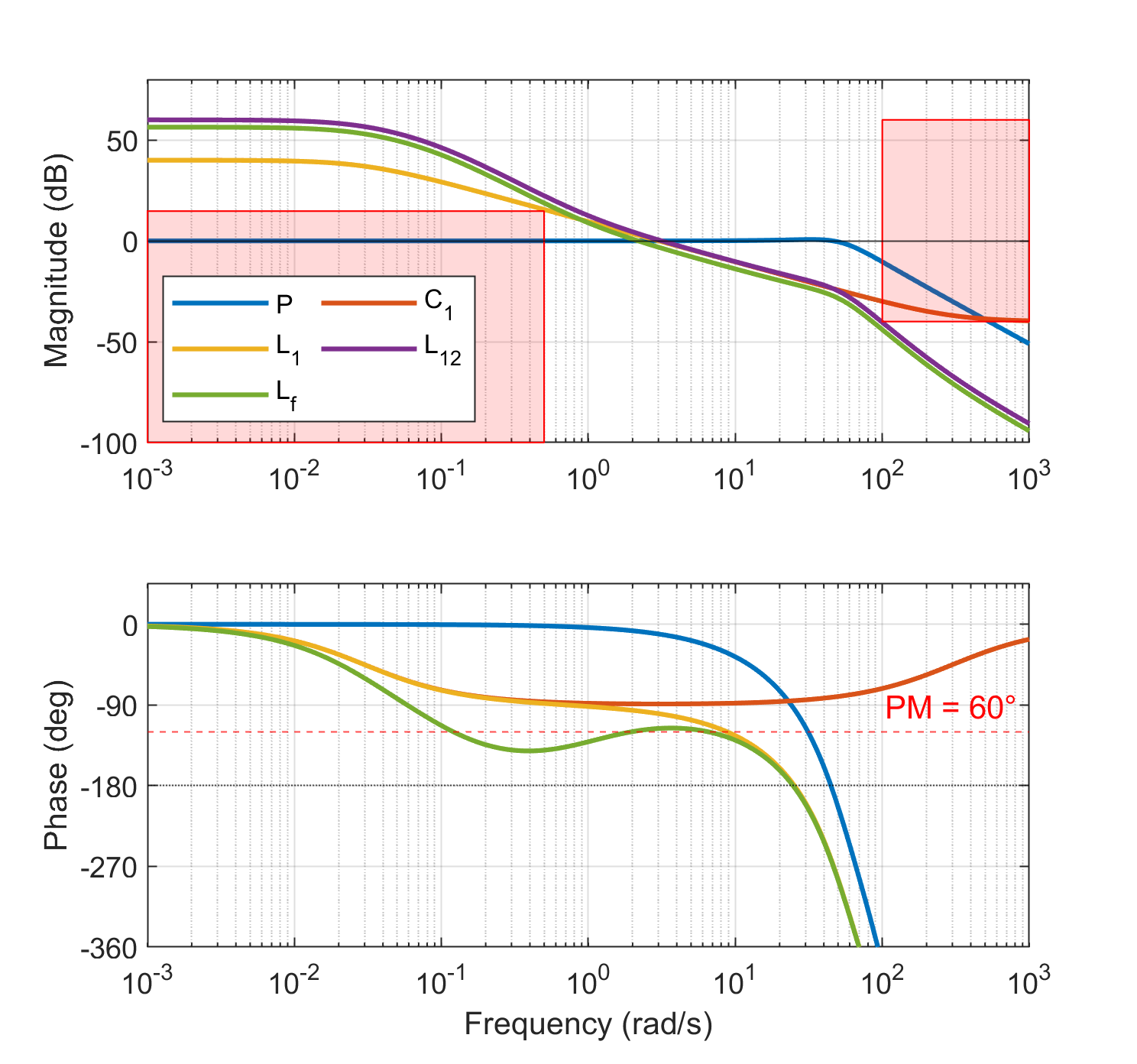}
\caption{Loop shaping, rotation channel: $P_\theta$, lag $C_1$, and loops $C_1P_\theta$, $C_1C_{LAG}P_\theta$ and the final $L_\theta$. Shaded: S2 and S5 restricted regions.}
\label{fig:loopshape}
\end{figure}

\begin{figure}[tbh]
\centering
\includegraphics[width=0.95\columnwidth]{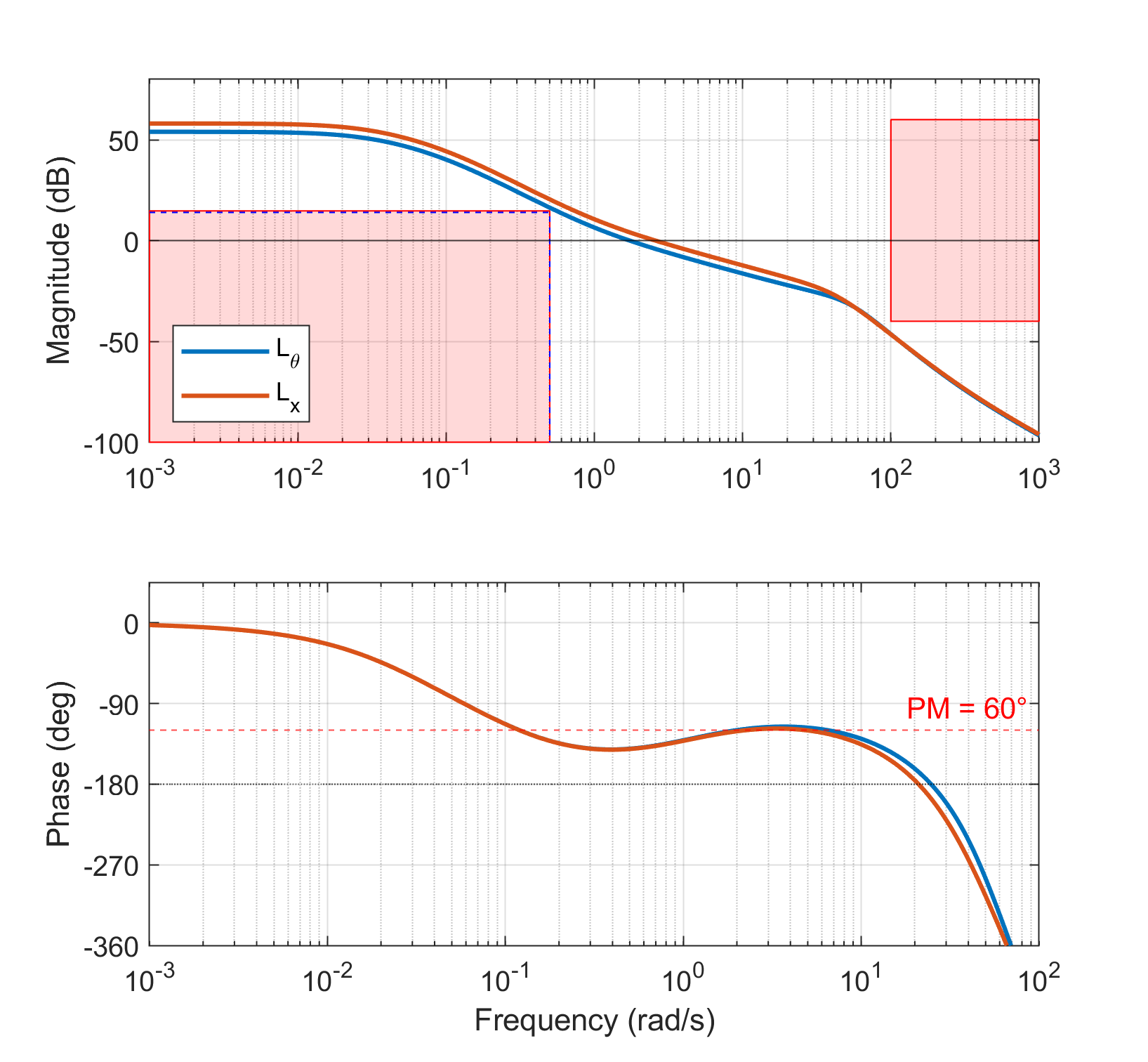}
\caption{Final loops $L_\theta$ and $L_x$. Shaded: S2 (rotation) and S5 regions; dashed: S2 bound for translation.}
\label{fig:finalloops}
\end{figure}

\begin{figure}[tbh]
\centering
\includegraphics[width=0.95\columnwidth]{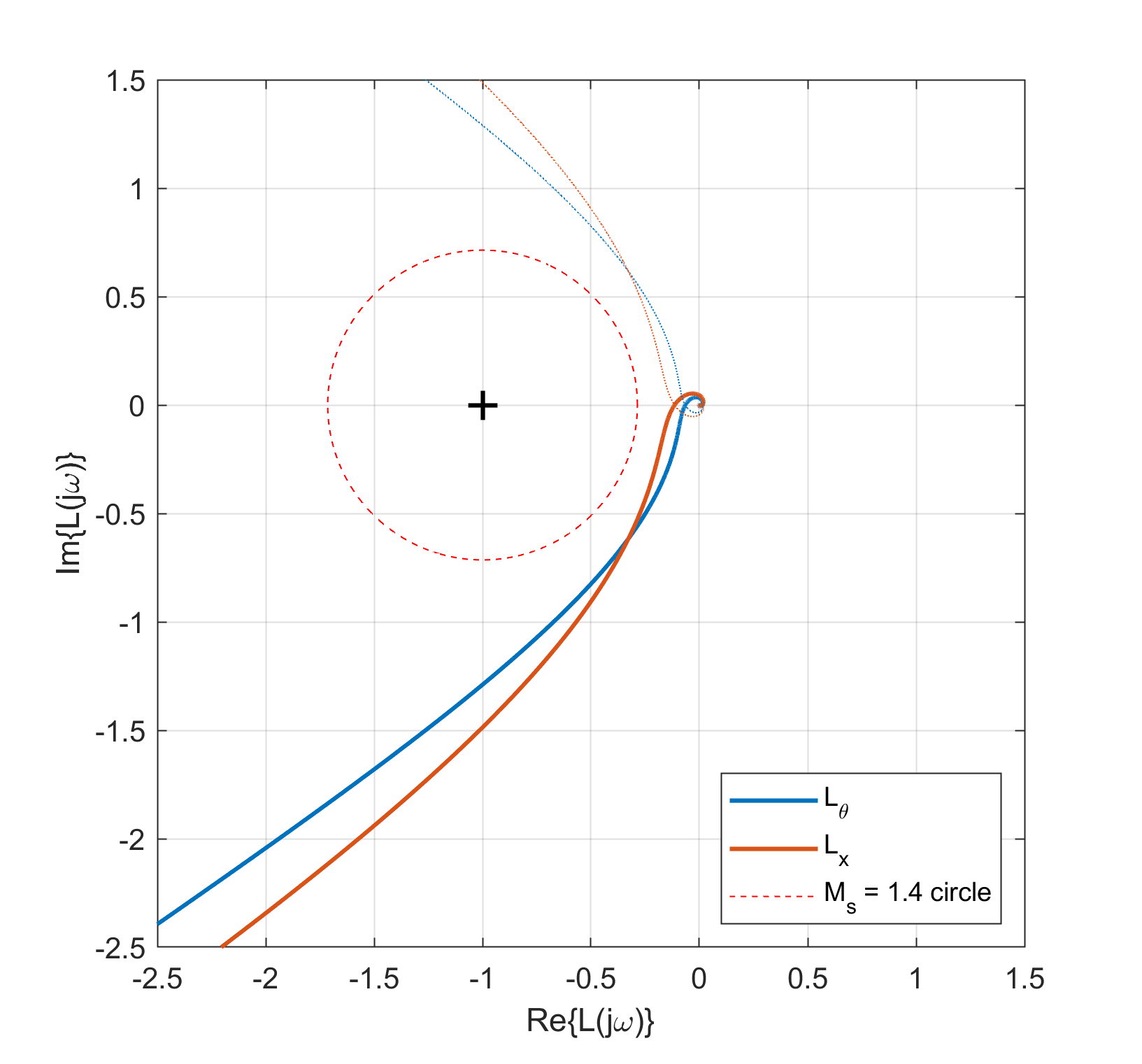}
\caption{Nyquist plots of $L_\theta$ and $L_x$; both remain outside the $M_s = 1.4$ circle centered at $-1$.}
\label{fig:nyquist}
\end{figure}

We follow a loop shaping design method to meet the design specifications. The steps are shown for the rotation channel below while the translation channel follows the same process.

\begin{itemize}
\item \textit{Unity feedback and constant gain:} With $C = 1$ the loop is unstable: $|P_\theta|$ peaks slightly above unity at the phase crossover ($\omega_{180} = 44.7$~rad/s), so GM $= -0.1$~dB. A constant gain cannot meet S1 and S5 together: S1 requires $C \ge \sim100$, whereas S5 requires $C \le 0.01/|P_\theta(j100)| = 0.033$. The controller gain must therefore fall by a factor of about $3000$ between DC and 100~rad/s, requiring a lag compensator.

\item \textit{$\omega_{gc}$:} Because $|P_\theta| \approx 1$ up to 15~rad/s, well beyond crossover, the slope of $|L_o|$ near crossover must come from $C$. With $\omega_r \le \omega_{gc} \le \omega_s$, we draw $-20$~dB/decade lines through the S2 and S5 corners of $|C|$, $14.74$~dB at $\omega_r$ and $-40 + 10.41 = -29.59$~dB at $\omega_s$. Their intersections with the 0~dB line give the tentative bound $2.73 \le \omega_{gc} \le 3.32$~rad/s, and we choose $\omega_{gc} = 3$~rad/s. By the Bode gain--phase relationship, a $-20$~dB/decade controller has $\angle C(j\omega_{gc}) = -90^\circ$, so $\mathrm{PM} = 90^\circ + \angle P_\theta(j3) = 79^\circ \ge 60^\circ$ and no lead is needed.

\item \textit{Lag Compensator:} We use a lag compensator,
\begin{align}
C_1(s) =& K\,\frac{T_1 s + 1}{\alpha_1 T_1 s + 1}, \\ \qquad \omega_M =& \frac{1}{T_1\sqrt{\alpha_1}}, \qquad  |C_1(j\omega_M)| = \frac{K}{\sqrt{\alpha_1}} .
\end{align}
S1 gives $K = C(0) = 100$. Placing $\omega_M = \omega_{gc}$ centers the lag's $-20$~dB/decade region on crossover, so that it spans both the S2 and the S5 bands. The crossover condition $K\,|P_\theta(j3)|/\sqrt{\alpha_1} = 1$ gives $\alpha_1 = 10^4$, and $T_1 = 1/(\omega_M\sqrt{\alpha_1}) = 1/300$~s, so
\begin{equation}
C_1(s) = 100\,\frac{s/300 + 1}{33.3\,s + 1} .
\end{equation}
All specifications are met; however, the gap between $|C_1P_\theta|$ and the S2 and S5 zones is very narrow (Table~\ref{tab:design}). Meanwhile, PM is about $20^\circ$ above the chosen $60^\circ$.

\item \textit{Second lag:} With a single $-20$~dB/decade slope, the S2 and S5 margins of the rotation channel together cannot exceed the $20\log_{10}(3.32/2.73) = 1.7$~dB between the two lines; changing $\omega_{gc}$ only moves margin from one specification to the other. We therefore spend the unused phase margin on low-frequency gain with a second lag,
\begin{equation}
C_{LAG}(s) = \alpha_2\,\frac{T_2 s + 1}{\alpha_2 T_2 s + 1}, \qquad \alpha_2 = 10, \quad T_2 = 1~\text{s},
\end{equation}
whose corners, 0.1 and 1~rad/s, lie between $\omega_r$ and $\omega_{gc}$. It raises $|L_o(j\omega_r)|$ by $20\log_{10}|C_{LAG}(j0.5)| = 6.8$~dB, leaves S5 unchanged, and costs $\arctan 3 - \arctan 30 = -16.5^\circ$ at $\omega_{gc} = 3$~rad/s. The S2 margin rises to 7.6~dB while the S5 margin stays at 0.4~dB, and PM falls to $64^\circ$ (Table~\ref{tab:design}).

\item \textit{Gain adjustment:} Equalizing S2 and S5 margins requires scaling the gain by $g=-(7.6 - 0.4)/2 = -3.6$~dB$\approx0.66$. We scale down $K = 66$, and each margin becomes 4.0~dB. S1 still holds with $C(0) = K\alpha_2 = 660 \ge 99.1$. The crossover moves to 2.18~rad/s, slightly below the tentative bound of 2.73~rad/s and PM reduces to $61.3^\circ$. The translation channel follows the same steps: S1 gives $K = 102 \ge 101.1$, and $g =-1.9$~dB $\approx0.80$ gives $K = 82$. The final controllers are
\begin{align}
C_\theta(s) &= 66\,\frac{s/300 + 1}{33.3\,s + 1}\cdot 10\,\frac{s + 1}{10\,s + 1}, \label{eq:Ctheta}\\
C_x(s) &= 82\,\frac{s/300 + 1}{33.3\,s + 1}\cdot 10\,\frac{s + 1}{10\,s + 1}. \label{eq:Cx}
\end{align}
Since $P_i$, $C_1$ and $C_{LAG}$ are stable, $L_o$ has no right-half-plane poles, and the Nyquist plots (Fig.~\ref{fig:nyquist}) neither encircle $-1$ nor enter the $M_s = 1.4$ circle, so both closed loops are stable with $M_s = 1.13$ and $1.19$. The delay margins $\mathrm{PM}/\omega_{gc}$ (PM in rad) are 0.49~s and 0.41~s, about ten times the identified delays.
\end{itemize}
\begin{table}[tbh]
\caption{Loop-Shaping Design Progression}
\label{tab:design}
\centering
\footnotesize
\setlength{\tabcolsep}{4pt}
\begin{tabular}{@{}lrrrrrr@{}}
\toprule
Loop & $\omega_{gc}$ & PM & GM & $M_s$ & S2 & S5 \\
 & (rad/s) & ($^\circ$) & (dB) & & (dB) & (dB) \\
\midrule
$C_1P_\theta$ & 3.00 & 80.3 & 17.9 & 1.18 & $+0.8$ & $+0.4$ \\
$C_1C_{LAG}P_\theta$ & 3.15 & 64.0 & 17.7 & 1.20 & $+7.6$ & $+0.4$ \\
$L_\theta$ (final) & 2.18 & 61.3 & 21.3 & 1.13 & $+4.0$ & $+4.0$ \\
$L_x$ (final) & 2.58 & 61.3 & 18.9 & 1.19 & $+6.5$ & $+6.5$ \\
\midrule
Spec & & $\ge 60$ & $\ge 10.9$ & $\le 1.4$ & $\ge 0$ & $\ge 0$ \\
\bottomrule
\end{tabular}
\end{table}

\subsection{Closed-Loop Step Analysis (Gang of Four)}
\label{sec:gof}
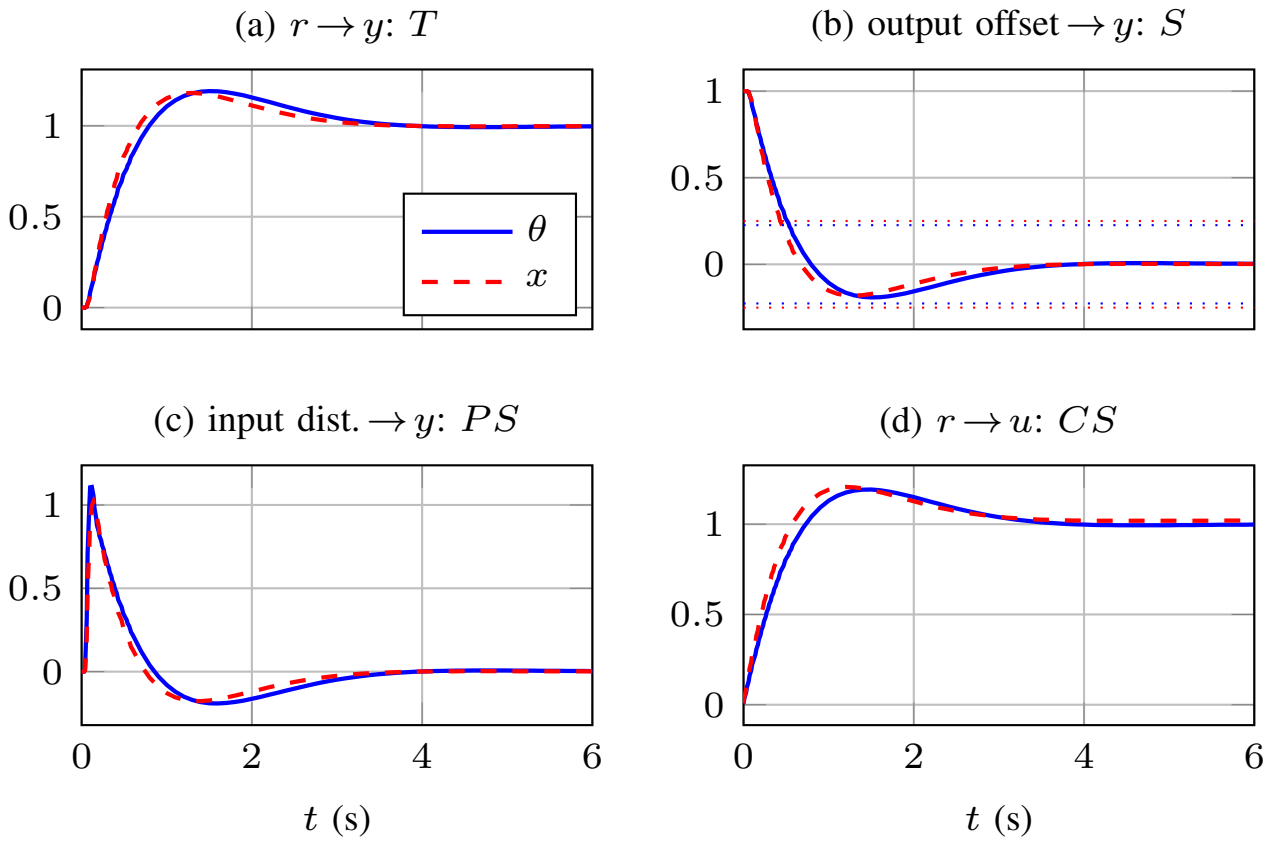
\begin{figure}[t]
\centering
\begin{tikzpicture}
\begin{groupplot}[group style={group size=2 by 2, horizontal sep=1.0cm, vertical sep=0.9cm},
  width=0.56\columnwidth, height=3.3cm, xmin=0, xmax=6, grid=major,
  title style={font=\scriptsize, yshift=-1ex}, tick label style={font=\scriptsize},
  label style={font=\scriptsize}, legend style={font=\scriptsize, at={(0.97,0.05)}, anchor=south east}]
\nextgroupplot[title={(a) $r\!\to\! y$: $T$},xticklabels={},]
\addplot[blue,thick] coordinates {(0.00,0.000) (0.01,0.000) (0.03,0.000) (0.04,0.000) (0.06,0.006) (0.07,0.024) (0.09,0.052) (0.10,0.085) (0.12,0.120) (0.14,0.153) (0.15,0.185) (0.17,0.216) (0.18,0.245) (0.20,0.274) (0.21,0.301) (0.23,0.329) (0.24,0.356) (0.26,0.382) (0.27,0.408) (0.29,0.433) (0.30,0.458) (0.32,0.482) (0.33,0.506) (0.35,0.529) (0.36,0.551) (0.38,0.573) (0.39,0.594) (0.41,0.615) (0.42,0.636) (0.43,0.656) (0.45,0.675) (0.47,0.694) (0.48,0.713) (0.49,0.731) (0.51,0.748) (0.53,0.765) (0.54,0.782) (0.56,0.798) (0.57,0.814) (0.58,0.829) (0.60,0.844) (0.70,0.933) (0.80,1.005) (0.90,1.062) (1.00,1.107) (1.10,1.140) (1.20,1.164) (1.30,1.179) (1.40,1.188) (1.50,1.191) (1.60,1.190) (1.70,1.185) (1.80,1.177) (1.90,1.168) (2.00,1.156) (2.10,1.144) (2.20,1.132) (2.30,1.119) (2.40,1.106) (2.50,1.094) (2.60,1.082) (2.70,1.071) (2.80,1.061) (2.90,1.052) (3.00,1.043) (3.10,1.035) (3.20,1.028) (3.30,1.022) (3.40,1.017) (3.50,1.012) (3.60,1.008) (3.70,1.005) (3.80,1.002) (3.90,1.000) (4.00,0.998) (4.10,0.996) (4.20,0.995) (4.30,0.994) (4.40,0.994) (4.50,0.993) (4.60,0.993) (4.70,0.993) (4.80,0.993) (4.90,0.993) (5.00,0.994) (5.10,0.994) (5.20,0.994) (5.30,0.995) (5.40,0.995) (5.50,0.995) (5.60,0.996) (5.70,0.996) (5.80,0.996) (5.90,0.997) (6.00,0.997)};
\addplot[red,thick,dashed] coordinates {(0.00,0.000) (0.01,0.000) (0.03,0.000) (0.04,0.000) (0.06,0.005) (0.07,0.020) (0.09,0.046) (0.10,0.079) (0.12,0.116) (0.14,0.155) (0.15,0.195) (0.17,0.234) (0.18,0.272) (0.20,0.308) (0.21,0.343) (0.23,0.377) (0.24,0.410) (0.26,0.441) (0.27,0.472) (0.29,0.501) (0.30,0.530) (0.32,0.558) (0.33,0.585) (0.35,0.611) (0.36,0.636) (0.38,0.661) (0.39,0.684) (0.41,0.707) (0.42,0.729) (0.43,0.750) (0.45,0.771) (0.47,0.791) (0.48,0.810) (0.49,0.828) (0.51,0.846) (0.53,0.863) (0.54,0.880) (0.56,0.896) (0.57,0.911) (0.58,0.926) (0.60,0.940) (0.70,1.020) (0.80,1.080) (0.90,1.123) (1.00,1.152) (1.10,1.170) (1.20,1.179) (1.30,1.181) (1.40,1.178) (1.50,1.171) (1.60,1.162) (1.70,1.150) (1.80,1.138) (1.90,1.125) (2.00,1.112) (2.10,1.100) (2.20,1.088) (2.30,1.076) (2.40,1.066) (2.50,1.056) (2.60,1.048) (2.70,1.040) (2.80,1.033) (2.90,1.027) (3.00,1.022) (3.10,1.017) (3.20,1.014) (3.30,1.010) (3.40,1.007) (3.50,1.005) (3.60,1.003) (3.70,1.002) (3.80,1.001) (3.90,1.000) (4.00,0.999) (4.10,0.998) (4.20,0.998) (4.30,0.998) (4.40,0.997) (4.50,0.997) (4.60,0.997) (4.70,0.997) (4.80,0.997) (4.90,0.997) (5.00,0.997) (5.10,0.998) (5.20,0.998) (5.30,0.998) (5.40,0.998) (5.50,0.998) (5.60,0.998) (5.70,0.998) (5.80,0.998) (5.90,0.998) (6.00,0.998)};
\legend{$\theta$,$x$}
\nextgroupplot[title={(b) output offset $\!\to\! y$: $S$},xticklabels={},]
\addplot[blue,thick] coordinates {(0.00,1.000) (0.01,1.000) (0.03,1.000) (0.04,1.000) (0.06,0.994) (0.07,0.976) (0.09,0.948) (0.10,0.915) (0.12,0.880) (0.14,0.847) (0.15,0.815) (0.17,0.784) (0.18,0.755) (0.20,0.726) (0.21,0.699) (0.23,0.671) (0.24,0.644) (0.26,0.618) (0.27,0.592) (0.29,0.567) (0.30,0.542) (0.32,0.518) (0.33,0.494) (0.35,0.471) (0.36,0.449) (0.38,0.427) (0.39,0.406) (0.41,0.385) (0.42,0.364) (0.43,0.344) (0.45,0.325) (0.47,0.306) (0.48,0.287) (0.49,0.269) (0.51,0.252) (0.53,0.235) (0.54,0.218) (0.56,0.202) (0.57,0.186) (0.58,0.171) (0.60,0.156) (0.70,0.067) (0.80,-0.005) (0.90,-0.062) (1.00,-0.107) (1.10,-0.140) (1.20,-0.164) (1.30,-0.179) (1.40,-0.188) (1.50,-0.191) (1.60,-0.190) (1.70,-0.185) (1.80,-0.177) (1.90,-0.168) (2.00,-0.156) (2.10,-0.144) (2.20,-0.132) (2.30,-0.119) (2.40,-0.106) (2.50,-0.094) (2.60,-0.082) (2.70,-0.071) (2.80,-0.061) (2.90,-0.052) (3.00,-0.043) (3.10,-0.035) (3.20,-0.028) (3.30,-0.022) (3.40,-0.017) (3.50,-0.012) (3.60,-0.008) (3.70,-0.005) (3.80,-0.002) (3.90,0.000) (4.00,0.002) (4.10,0.004) (4.20,0.005) (4.30,0.006) (4.40,0.006) (4.50,0.007) (4.60,0.007) (4.70,0.007) (4.80,0.007) (4.90,0.007) (5.00,0.006) (5.10,0.006) (5.20,0.006) (5.30,0.005) (5.40,0.005) (5.50,0.005) (5.60,0.004) (5.70,0.004) (5.80,0.004) (5.90,0.003) (6.00,0.003)};
\addplot[red,thick,dashed] coordinates {(0.00,1.000) (0.01,1.000) (0.03,1.000) (0.04,1.000) (0.06,0.995) (0.07,0.980) (0.09,0.954) (0.10,0.921) (0.12,0.884) (0.14,0.845) (0.15,0.805) (0.17,0.766) (0.18,0.728) (0.20,0.692) (0.21,0.657) (0.23,0.623) (0.24,0.590) (0.26,0.559) (0.27,0.528) (0.29,0.499) (0.30,0.470) (0.32,0.442) (0.33,0.415) (0.35,0.389) (0.36,0.364) (0.38,0.339) (0.39,0.316) (0.41,0.293) (0.42,0.271) (0.43,0.250) (0.45,0.229) (0.47,0.209) (0.48,0.190) (0.49,0.172) (0.51,0.154) (0.53,0.137) (0.54,0.120) (0.56,0.104) (0.57,0.089) (0.58,0.074) (0.60,0.060) (0.70,-0.020) (0.80,-0.080) (0.90,-0.123) (1.00,-0.152) (1.10,-0.170) (1.20,-0.179) (1.30,-0.181) (1.40,-0.178) (1.50,-0.171) (1.60,-0.162) (1.70,-0.150) (1.80,-0.138) (1.90,-0.125) (2.00,-0.112) (2.10,-0.100) (2.20,-0.088) (2.30,-0.076) (2.40,-0.066) (2.50,-0.056) (2.60,-0.048) (2.70,-0.040) (2.80,-0.033) (2.90,-0.027) (3.00,-0.022) (3.10,-0.017) (3.20,-0.014) (3.30,-0.010) (3.40,-0.007) (3.50,-0.005) (3.60,-0.003) (3.70,-0.002) (3.80,-0.001) (3.90,0.000) (4.00,0.001) (4.10,0.002) (4.20,0.002) (4.30,0.002) (4.40,0.003) (4.50,0.003) (4.60,0.003) (4.70,0.003) (4.80,0.003) (4.90,0.003) (5.00,0.003) (5.10,0.002) (5.20,0.002) (5.30,0.002) (5.40,0.002) (5.50,0.002) (5.60,0.002) (5.70,0.002) (5.80,0.002) (5.90,0.002) (6.00,0.002)};
\addplot[blue,dotted,domain=0:6,samples=2] {0.226}; \addplot[blue,dotted,domain=0:6,samples=2] {-0.226};
\addplot[red,dotted,domain=0:6,samples=2] {0.25}; \addplot[red,dotted,domain=0:6,samples=2] {-0.25};
\nextgroupplot[title={(c) input dist. $\!\to\! y$: $PS$},xlabel={$t$ (s)},]
\addplot[blue,thick] coordinates {(0.00,0.000) (0.01,0.000) (0.03,0.001) (0.04,0.015) (0.06,0.312) (0.07,0.708) (0.09,0.987) (0.10,1.106) (0.12,1.108) (0.14,1.053) (0.15,0.984) (0.17,0.924) (0.18,0.878) (0.20,0.842) (0.21,0.813) (0.23,0.786) (0.24,0.759) (0.26,0.731) (0.27,0.704) (0.29,0.676) (0.30,0.649) (0.32,0.622) (0.33,0.596) (0.35,0.571) (0.36,0.546) (0.38,0.522) (0.39,0.498) (0.41,0.475) (0.42,0.453) (0.43,0.431) (0.45,0.409) (0.47,0.388) (0.48,0.367) (0.49,0.347) (0.51,0.328) (0.53,0.309) (0.54,0.290) (0.56,0.272) (0.57,0.255) (0.58,0.238) (0.60,0.221) (0.70,0.121) (0.80,0.038) (0.90,-0.028) (1.00,-0.080) (1.10,-0.120) (1.20,-0.150) (1.30,-0.170) (1.40,-0.183) (1.50,-0.190) (1.60,-0.191) (1.70,-0.188) (1.80,-0.182) (1.90,-0.174) (2.00,-0.163) (2.10,-0.152) (2.20,-0.139) (2.30,-0.127) (2.40,-0.114) (2.50,-0.102) (2.60,-0.090) (2.70,-0.078) (2.80,-0.067) (2.90,-0.057) (3.00,-0.048) (3.10,-0.040) (3.20,-0.033) (3.30,-0.026) (3.40,-0.020) (3.50,-0.015) (3.60,-0.011) (3.70,-0.007) (3.80,-0.004) (3.90,-0.001) (4.00,0.001) (4.10,0.003) (4.20,0.004) (4.30,0.005) (4.40,0.006) (4.50,0.006) (4.60,0.007) (4.70,0.007) (4.80,0.007) (4.90,0.007) (5.00,0.007) (5.10,0.006) (5.20,0.006) (5.30,0.006) (5.40,0.005) (5.50,0.005) (5.60,0.005) (5.70,0.004) (5.80,0.004) (5.90,0.004) (6.00,0.003)};
\addplot[red,thick,dashed] coordinates {(0.00,0.000) (0.01,0.000) (0.03,0.001) (0.04,0.008) (0.06,0.201) (0.07,0.491) (0.09,0.743) (0.10,0.911) (0.12,0.997) (0.14,1.021) (0.15,1.005) (0.17,0.968) (0.18,0.923) (0.20,0.875) (0.21,0.829) (0.23,0.786) (0.24,0.746) (0.26,0.709) (0.27,0.673) (0.29,0.639) (0.30,0.606) (0.32,0.575) (0.33,0.544) (0.35,0.514) (0.36,0.485) (0.38,0.457) (0.39,0.430) (0.41,0.404) (0.42,0.378) (0.43,0.354) (0.45,0.330) (0.47,0.307) (0.48,0.285) (0.49,0.263) (0.51,0.242) (0.53,0.222) (0.54,0.203) (0.56,0.184) (0.57,0.166) (0.58,0.149) (0.60,0.132) (0.70,0.036) (0.80,-0.037) (0.90,-0.091) (1.00,-0.129) (1.10,-0.154) (1.20,-0.169) (1.30,-0.176) (1.40,-0.177) (1.50,-0.173) (1.60,-0.165) (1.70,-0.155) (1.80,-0.144) (1.90,-0.132) (2.00,-0.119) (2.10,-0.107) (2.20,-0.094) (2.30,-0.083) (2.40,-0.072) (2.50,-0.062) (2.60,-0.053) (2.70,-0.045) (2.80,-0.037) (2.90,-0.031) (3.00,-0.025) (3.10,-0.020) (3.20,-0.016) (3.30,-0.012) (3.40,-0.009) (3.50,-0.007) (3.60,-0.005) (3.70,-0.003) (3.80,-0.001) (3.90,0.000) (4.00,0.001) (4.10,0.001) (4.20,0.002) (4.30,0.002) (4.40,0.002) (4.50,0.003) (4.60,0.003) (4.70,0.003) (4.80,0.003) (4.90,0.003) (5.00,0.003) (5.10,0.002) (5.20,0.002) (5.30,0.002) (5.40,0.002) (5.50,0.002) (5.60,0.002) (5.70,0.002) (5.80,0.002) (5.90,0.002) (6.00,0.002)};
\nextgroupplot[title={(d) $r\!\to\! u$: $CS$},xlabel={$t$ (s)},]
\addplot[blue,thick] coordinates {(0.00,0.007) (0.01,0.037) (0.03,0.067) (0.04,0.098) (0.06,0.129) (0.07,0.160) (0.09,0.190) (0.10,0.220) (0.12,0.250) (0.14,0.279) (0.15,0.307) (0.17,0.334) (0.18,0.361) (0.20,0.387) (0.21,0.413) (0.23,0.438) (0.24,0.462) (0.26,0.486) (0.27,0.510) (0.29,0.533) (0.30,0.555) (0.32,0.577) (0.33,0.599) (0.35,0.619) (0.36,0.640) (0.38,0.660) (0.39,0.679) (0.41,0.698) (0.42,0.716) (0.43,0.734) (0.45,0.752) (0.47,0.769) (0.48,0.785) (0.49,0.801) (0.51,0.817) (0.53,0.832) (0.54,0.847) (0.56,0.861) (0.57,0.875) (0.58,0.889) (0.60,0.902) (0.70,0.980) (0.80,1.043) (0.90,1.092) (1.00,1.130) (1.10,1.157) (1.20,1.175) (1.30,1.186) (1.40,1.191) (1.50,1.192) (1.60,1.188) (1.70,1.181) (1.80,1.172) (1.90,1.161) (2.00,1.150) (2.10,1.137) (2.20,1.124) (2.30,1.112) (2.40,1.099) (2.50,1.087) (2.60,1.076) (2.70,1.066) (2.80,1.056) (2.90,1.047) (3.00,1.039) (3.10,1.032) (3.20,1.025) (3.30,1.020) (3.40,1.015) (3.50,1.010) (3.60,1.007) (3.70,1.004) (3.80,1.001) (3.90,0.999) (4.00,0.998) (4.10,0.996) (4.20,0.995) (4.30,0.995) (4.40,0.994) (4.50,0.994) (4.60,0.994) (4.70,0.994) (4.80,0.994) (4.90,0.994) (5.00,0.994) (5.10,0.995) (5.20,0.995) (5.30,0.995) (5.40,0.996) (5.50,0.996) (5.60,0.997) (5.70,0.997) (5.80,0.997) (5.90,0.997) (6.00,0.998)};
\addplot[red,thick,dashed] coordinates {(0.00,0.008) (0.01,0.045) (0.03,0.083) (0.04,0.122) (0.06,0.160) (0.07,0.199) (0.09,0.237) (0.10,0.275) (0.12,0.311) (0.14,0.347) (0.15,0.381) (0.17,0.415) (0.18,0.447) (0.20,0.479) (0.21,0.509) (0.23,0.539) (0.24,0.567) (0.26,0.595) (0.27,0.622) (0.29,0.647) (0.30,0.672) (0.32,0.697) (0.33,0.720) (0.35,0.743) (0.36,0.764) (0.38,0.785) (0.39,0.806) (0.41,0.825) (0.42,0.844) (0.43,0.863) (0.45,0.880) (0.47,0.897) (0.48,0.913) (0.49,0.929) (0.51,0.944) (0.53,0.958) (0.54,0.972) (0.56,0.986) (0.57,0.998) (0.58,1.011) (0.60,1.023) (0.70,1.089) (0.80,1.137) (0.90,1.170) (1.00,1.191) (1.10,1.202) (1.20,1.206) (1.30,1.204) (1.40,1.198) (1.50,1.189) (1.60,1.178) (1.70,1.166) (1.80,1.153) (1.90,1.139) (2.00,1.127) (2.10,1.114) (2.20,1.102) (2.30,1.091) (2.40,1.082) (2.50,1.072) (2.60,1.064) (2.70,1.057) (2.80,1.051) (2.90,1.045) (3.00,1.040) (3.10,1.036) (3.20,1.033) (3.30,1.030) (3.40,1.027) (3.50,1.025) (3.60,1.024) (3.70,1.022) (3.80,1.021) (3.90,1.020) (4.00,1.020) (4.10,1.019) (4.20,1.019) (4.30,1.019) (4.40,1.019) (4.50,1.019) (4.60,1.019) (4.70,1.019) (4.80,1.019) (4.90,1.019) (5.00,1.019) (5.10,1.019) (5.20,1.019) (5.30,1.019) (5.40,1.019) (5.50,1.019) (5.60,1.020) (5.70,1.020) (5.80,1.020) (5.90,1.020) (6.00,1.020)};
\end{groupplot}
\end{tikzpicture}
\caption{Unit step responses of the Gang of Four for the rotation ($\theta$, solid) and translation ($x$, dashed) channels. In (b) the dotted lines mark the tolerance bands $\pm\epsilon_i/d_i$.}
\label{fig:gof}
\end{figure}

Before considering pose uncertainty, the nominal loops were checked in the time domain through the unit step responses of the four closed-loop transfer functions
\begin{equation}
\begin{aligned}
T&=\frac{P_iC}{1+P_iC}, & S&=\frac{1}{1+P_iC},\\
PS&=\frac{P_i}{1+P_iC}, & CS&=\frac{C}{1+P_iC},
\end{aligned}
\end{equation}
which map a reference, an output offset ($y_i = S\,d_i$) and a plant-input disturbance to the output, and a reference to the control effort. All four settle (Fig.~\ref{fig:gof}), confirming internal stability of the nominal loops; Table~\ref{tab:gof} summarizes the responses. The dominant closed-loop poles, $-1.13 \pm 0.99j$ ($\theta$) and $-1.44 \pm 0.94j$ ($x$), set the 3~s settling time, and the lag zeros close to them raise the overshoot of $T$ to about 19\,\% despite PM $= 61.3^\circ$. An input disturbance passes through $P_i$ almost unattenuated for about 0.1~s, since $|P_i| \approx 1$ well above crossover, before the loop removes it. The control effort starts with almost no kick, $u(0^+) = C(\infty)$ (Table~\ref{tab:gof}), so the joint commands stay smooth and free of high-frequency camera noise (S5).

\begin{table}[t]
\caption{Gang of Four Step-Response Values (Unit Steps)}
\label{tab:gof}
\centering
\footnotesize
\setlength{\tabcolsep}{4pt}
\begin{tabular}{@{}llcc@{}}
\toprule
Step & Quantity & $\theta$ & $x$ \\
\midrule
$T$  & $t_r$ / $t_s$ (s) & 0.55 / 3.37 & 0.45 / 3.07 \\
     & Overshoot (\%) & 19.3 & 18.2 \\
$PS$ & Peak (at $t$, s) & 1.12 (0.11) & 1.02 (0.14) \\
$CS$ & $u(0^+)$ / peak & 0.007 / 1.19 & 0.008 / 1.21 \\
\bottomrule
\end{tabular}
\end{table}

\subsection{Robust Stability and Performance}

\begin{figure}
    \centering
    \includegraphics[width=0.95\linewidth]{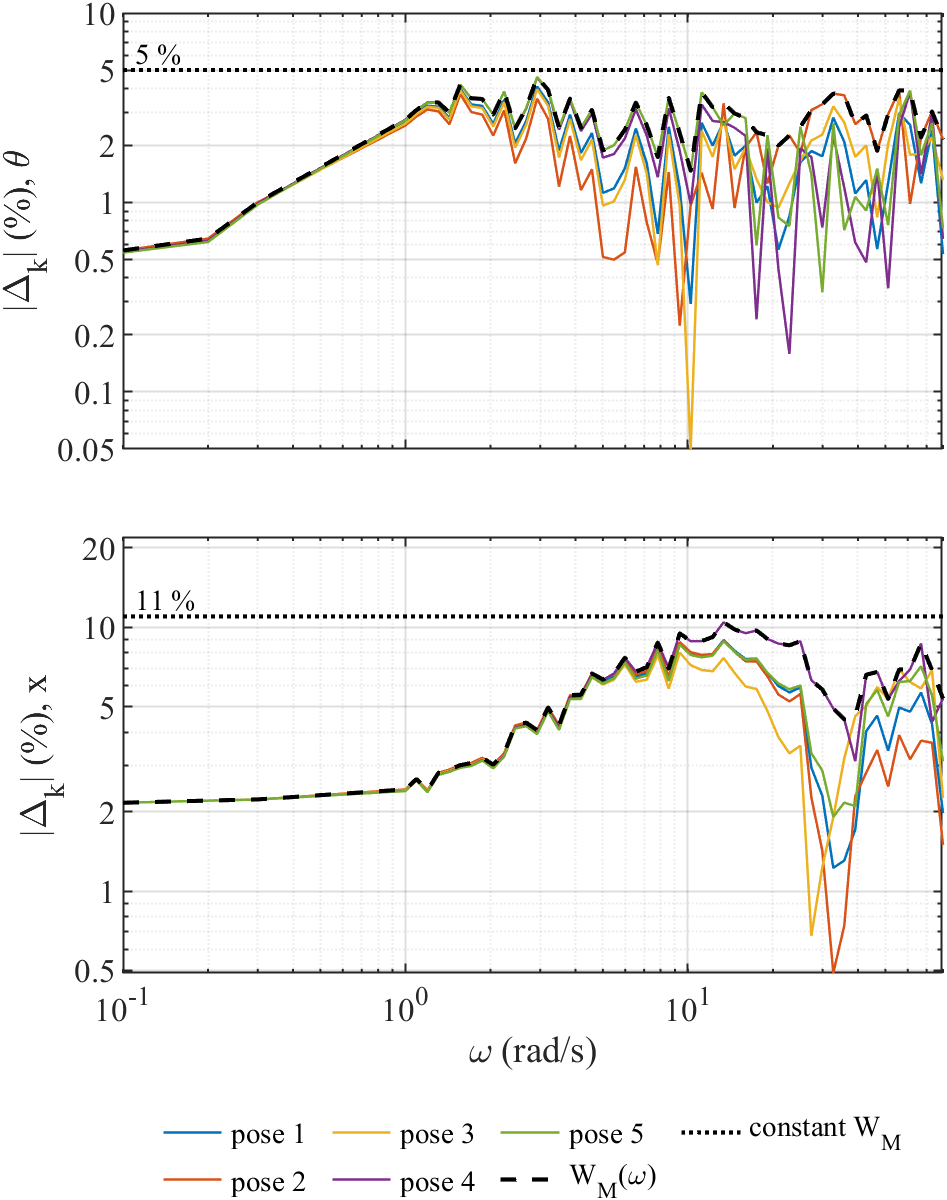}
    \caption{Multiplicative Uncertainty for different pose}
    \label{fig:uncertainty}
\end{figure}

\begin{figure}
    \centering
    \includegraphics[width=0.95\linewidth]{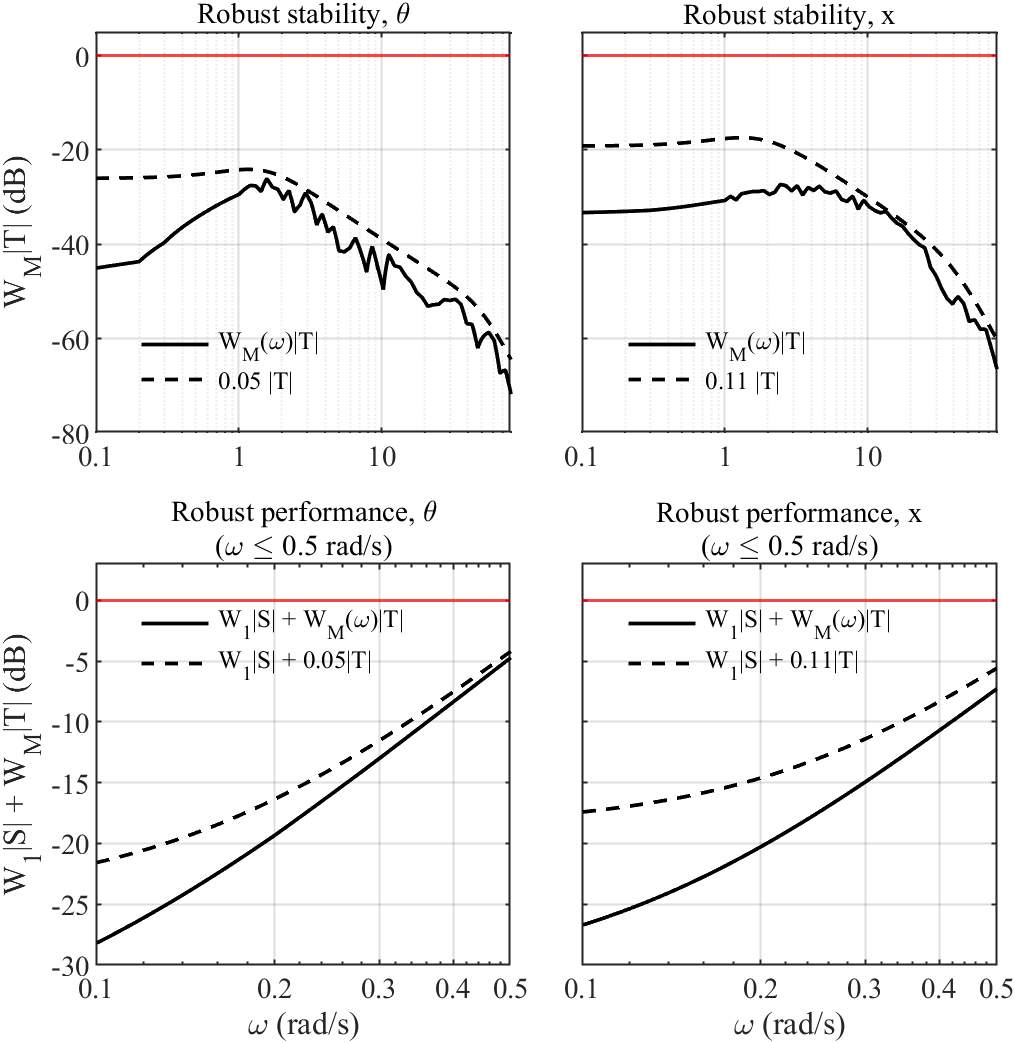}
    \caption{Robust stability and robust performance }
    \label{fig:robust}
\end{figure}

The controllers (\ref{eq:Ctheta})--(\ref{eq:Cx}) were designed on the nominal plants (\ref{eq:Ptheta})--(\ref{eq:Px}), identified at a single mold pose. A different mold pose changes the robot configuration $q_0$ and hence the plant. To quantify this, the frequency response of each channel was measured with the same stepped-sine procedure as in Section~\ref{sec:freq} at five slot poses: the nominal pose and four poses offset by $\pm 50$~mm in $x$ and $y$. 

\begin{itemize}
\item \textit{Multiplicative uncertainty:} Writing the measured plant at pose $k$ as $\hat{P}_{i,k} = (1 + \Delta_{M,k})P_i$ gives
\begin{equation}
\Delta_{M,k}(j\omega) = \frac{\hat{P}_{i,k}(j\omega)}{P_i(j\omega)} - 1, \qquad k = 1,\dots,5 .
\end{equation}
Over all poses and frequencies, $\max|\Delta_{M,k}| = 0.046$ for rotation and $0.105$ for translation. We bound the uncertainty by a constant that lies above every pose and frequency, $W_{M,\theta} = 0.05$ and $W_{M,x} = 0.11$. Fig.~\ref{fig:uncertainty} shows the measured plants inside the resulting band $|P_i|(1 \pm W_{M,i})$.

\item \textit{Robust stability:} The closed loop remains stable for every plant in the set if $|T(j\omega)\Delta_M(j\omega)| < 1$, which is guaranteed by
\begin{equation}
W_{M,i}\,|T(j\omega)| < 1, \qquad \forall\omega .
\end{equation}
The peak of $|T|$ is 1.24 at 1.16~rad/s for rotation and 1.23 at 1.30~rad/s for translation, so $W_{M,i}\|T\|_\infty = 0.062$ and $0.135$ ($-24$~dB and $-17$~dB, Fig.~\ref{fig:robust}).

\item \textit{Robust performance:} With the performance weight taken from S2, $W_1 = W_i$ for $\omega \le \omega_r = 0.5$~rad/s, and the uncertainty weight $W_2 = W_{M,i}$, robust performance requires
\begin{equation}
W_i\,|S(j\omega)| + W_{M,i}\,|T(j\omega)| < 1, \qquad \omega \le \omega_r .
\end{equation}
Above $\omega_r$, where S2 imposes no requirement, the condition reduces to robust stability. The left side is largest at $\omega_r$ (Fig.~\ref{fig:robust}):
\begin{align}
\theta:&\; 4.46(0.126) + 0.05(1.094) = 0.618 < 1, \nonumber\\
x:&\; 4.00(0.102) + 0.11(1.077) = 0.526 < 1. \nonumber
\end{align}
Both channels achieve robust performance without retuning. 

\item \textit{Margins at each pose:} Evaluated directly on the measured loops $C_i\hat{P}_{i,k}$, all five poses give $\mathrm{PM} \ge 59.2^\circ$, $\mathrm{GM} \ge 18.9$~dB and $M_s \le 1.22$, satisfying S3 and S4. The PM is slightly below the $61.3^\circ$ of the nominal model.

\end{itemize}

\section{Simulation Validation}
\label{sec:validation}

\begin{figure}[t]
  \centering
  \includegraphics[width=\columnwidth]{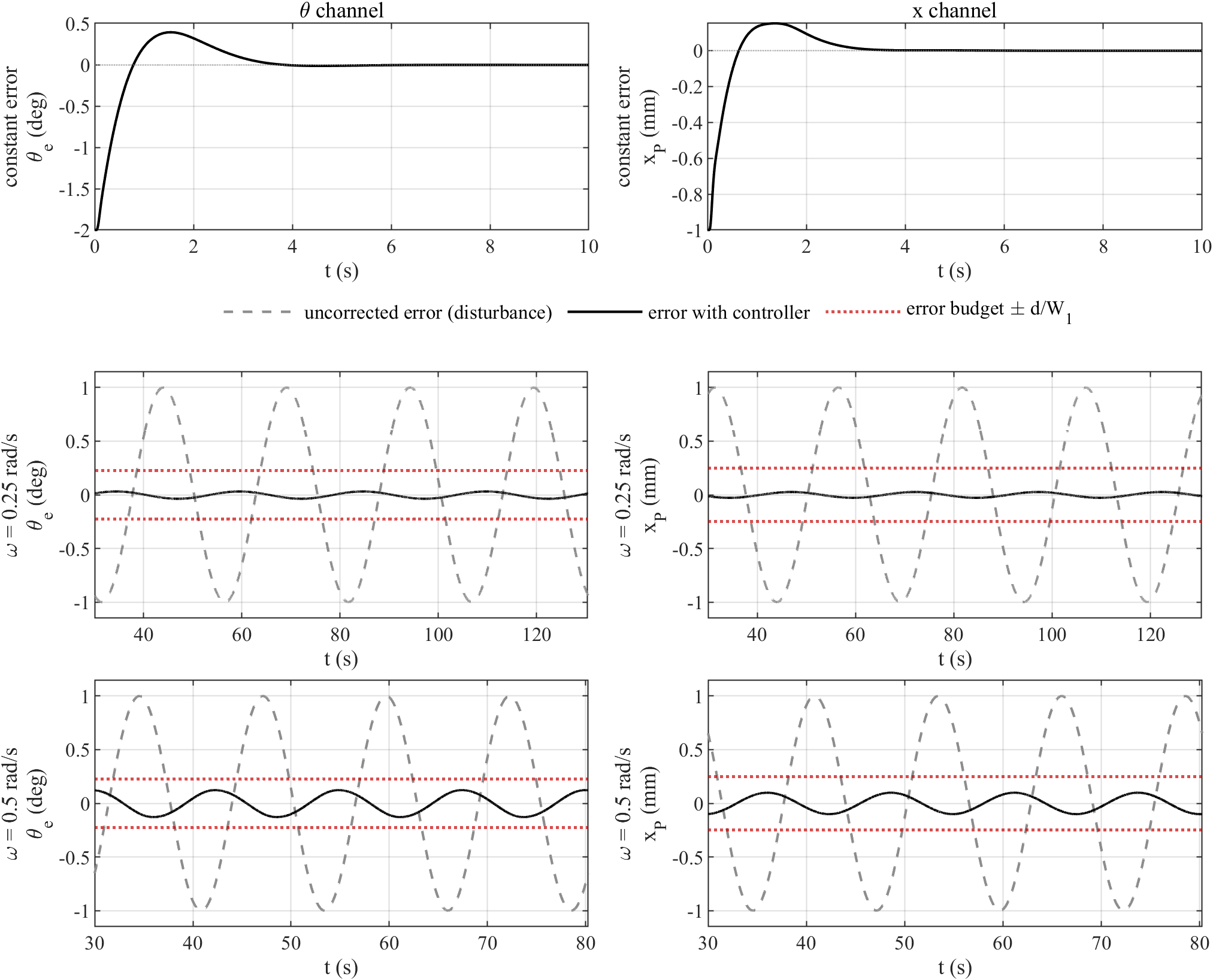}
  \caption{Closed-loop validation on the UR5e model. Top: response to the constant mount error ($2^\circ$) and calibration drift (1~mm). Middle and bottom: steady-state error under a sinusoidal disturbance of $1^\circ$ ($\theta$) or 1~mm ($x$) at $\omega = 0.25$ and 0.5~rad/s, applied to one channel at a time. The dotted lines mark the error budget $\pm d/W_1$.}
  \label{fig:eval_constant}
\end{figure}

The designed controllers were validated in closed loop on the time-domain model of the UR5e used for identification. The model includes the rigid-body dynamics of the arm and tool, the joint PD servos with friction and torque limits, and a camera that samples at 60~fps and delivers each frame 32~ms later. We assumed camera noise is zero. Two tests were run at the nominal pose (slot at $(0.40, 0.20)$~m): a response to constant errors, and the rejection of a sinusoidal disturbance in each channel separately. The results are shown in Fig.~\ref{fig:eval_constant}.

\subsection{Constant Errors}

At $t = 0$ the simulation started with a $2^\circ$ tip mount error and a 1~mm camera-to-robot calibration drift. Both channels remove the error with a single, damped overshoot (Fig.~\ref{fig:eval_constant}, top).
\begin{itemize}
  \item \textbf{Rotation channel:} $\theta_e$ crosses zero after about 0.8~s. It overshoots by $0.39^\circ$ (19.6\,\%) at $t \approx 1.5$~s and stays within 2\,\% of the initial error after 3.3~s.
  \item \textbf{Translation channel:} the faster $x$ loop overshoots by 0.15~mm (15\,\%) at $t \approx 1.4$~s and settles in 2.8~s.
\end{itemize}
Our designed lag--lag controllers have finite DC gain, so a small static error remains at the steady state. Its predicted value is $1/(1 + C(0)P(0))$ of the initial error: 0.15\,\% for $\theta$ and 0.12\,\% for $x$. The simulated errors are $0.0030^\circ$ (0.15\,\%) and 0.0011~mm (0.11\,\%) which is in agreement with the prediction and remains below the insertion clearance of 0.70~mm.

\subsection{Sinusoidal Disturbance Rejection}
\label{sec:sine}

To test performance specification S2, a sinusoidal disturbance $d(t) = d_0 \sin \omega t$ was injected into one channel at a time with $d_0 = 1^\circ$ for the rotation channel and  $d_0 = 1$~mm for the translation channel.

The specification requires the residual to stay within the error budget $\varepsilon = d_0/W_1$ for $\omega \le 0.5$~rad/s, with $W_1 = 4.46$ ($\theta$) and $4.00$ ($x$). This gives $\pm 0.224^\circ$ and $\pm0.25$~mm (dotted lines in Fig.~\ref{fig:eval_constant}). In every case the error stays well inside the budget. 
\begin{itemize}
  \item \textbf{At 0.25~rad/s:} the residuals are $0.034^\circ$ and 0.027~mm, which use 15\,\% and 11\,\% of the budget.
  \item \textbf{At the band edge, 0.5~rad/s:}  The residuals rise to $0.126^\circ$ (56\,\% of the budget) and 0.10~mm (40\,\%).
\end{itemize}
The rotation channel is therefore the critical one, with a margin of 5~dB to the specification at the band edge. 

\section{Conclusion}
In this paper, we presented a camera-feedback correction loop that compensates for tool deflection and mold drift in a precision insertion task. By commanding corrections about the tool pivot, we decoupled the angular and linear offsets into two SISO loops, identified each channel from stepped-sine frequency responses as a second-order plant with pure delay, and translated the insertion clearance into controller specifications. Our loop-shaping design yields lag-lag controllers with PM $= 61.3^\circ$ and delay margins about ten times the identified delays, and both channels achieve robust stability and robust performance across mold poses without retuning. Closed-loop simulation on a UR5e model confirms that both channels reject a constant offset and a sinusoidal disturbance within the error budget.

Since the rotation channel is the critical one (Section~\ref{sec:sine}), reallocating part of the error budget from the translation channel to the rotation channel would widen the narrow margin between the S2 and S5 constraints; we leave this iteration for future work. The long settling time (2.8--3.3~s) may also reduce throughput, so a settling-time specification can be added. Finally, the controller needs to be reviewed with the Original Equipment Manufacturer (OEM) and implemented on the Omron Viper robot in the manufacturing plant.

\section{Acknowledgment} The authors used Generative AI to improve the readability of the manuscript and to interact with Matlab Robotics Toolbox.


\begin{thebibliography}{99}
\bibitem{pintelon2012}
R.~Pintelon and J.~Schoukens, \emph{System Identification: A Frequency Domain Approach}, 2nd~ed. Hoboken, NJ, USA: Wiley-IEEE Press, 2012.
\bibitem{pomares2019visual}
J.~Pomares, ``Visual servoing in robotics,'' \emph{Electronics}, vol.~8, no.~11, p.~1298, Nov. 2019, doi: 10.3390/electronics8111298.

\bibitem{shen2023learning}
Y.~Shen, Q.~Jia, R.~Wang, Z.~Huang, and G.~Chen, ``Learning-based visual servoing for high-precision peg-in-hole assembly,'' \emph{Actuators}, vol.~12, no.~4, p.~144, Apr. 2023, doi: 10.3390/act12040144.

\bibitem{rosales2024visual}
A.~Rosales, T.~Heikkil{\"a}, and M.~Suomalainen, ``Visual servoing based on 3D features: Design and implementation for robotic insertion tasks,'' \emph{arXiv preprint arXiv:2405.18830}, 2024, doi: 10.48550/arXiv.2405.18830.

\bibitem{vieira2024performance}
R.~Vieira, D.~Silva, E.~Ribeiro, L.~Perdigoto, and P.~J. Coelho, ``Performance evaluation of computer vision algorithms in a programmable logic controller: An industrial case study,'' \emph{Sensors}, vol.~24, no.~3, p.~843, Jan. 2024, doi: 10.3390/s24030843.

\bibitem{maslanka2025integration}
M.~Ma{\'s}lanka, D.~Jancarczyk, and J.~Rysinski, ``Integration of machine vision and PLC-based control for scalable quality inspection in Industry 4.0,'' \emph{Sensors}, vol.~25, no.~20, p.~6383, 2025, doi: 10.3390/s25206383.

\bibitem{liang2026plc}
W.~Liang, H.~Jia, X.~Zhao, and Y.~Li, ``A PLC--vision bilateral stage consistency verification method for virtual commissioning of discrete assembly lines,'' \emph{Machines}, vol.~14, no.~10, p.~1159, 2026, doi: 10.3390/machines14101159.

\bibitem{liu2024discrete}
C.~Liu, C.~Ye, H.~Shi, and W.~Lin, ``Discrete-time visual servoing control with adaptive image feature prediction based on manipulator dynamics,'' \emph{Sensors}, vol.~24, no.~14, p.~4626, Jul. 2024, doi: 10.3390/s24144626.

\bibitem{peng2022constrained}
X.~Peng, J.~Li, B.~Li, and J.~Wu, ``Constrained image-based visual servoing of robot manipulator with third-order sliding-mode observer,'' \emph{Machines}, vol.~10, no.~6, p.~465, Jun. 2022, doi: 10.3390/machines10060465.

\bibitem{gudin2008robust}
R.~Gudin, ``Robust control using dead-time compensators,'' M.S. thesis, Technion -- Israel Institute of Technology, Haifa, Israel, 2008.

\bibitem{galdos2007robust}
G.~Galdos, A.~Karimi, and R.~Longchamp, ``Robust loop shaping controller design for spectral models by quadratic programming,'' in \emph{Proc. 46th IEEE Conf. Decision and Control (CDC)}, New Orleans, LA, USA, Dec. 2007, pp. 171--176, doi: 10.1109/CDC.2007.4434449.
\end{thebibliography}
\end{document}